\documentclass[11pt]{article}
\usepackage[T1]{fontenc}
\usepackage[utf8]{inputenc}
\usepackage{lmodern}
\usepackage{textcomp}
\usepackage[letterpaper,margin=1in]{geometry}
\usepackage{amsmath,amssymb}
\usepackage{microtype}
\usepackage{graphicx}
\usepackage{xcolor}
\usepackage{longtable,booktabs,array,calc}
\usepackage{caption}
\usepackage{newunicodechar}
\newunicodechar{∪}{\ensuremath{\cup}}
\newunicodechar{∩}{\ensuremath{\cap}}
\newunicodechar{→}{\ensuremath{\rightarrow}}
\newunicodechar{≤}{\ensuremath{\leq}}
\newunicodechar{−}{\ensuremath{-}}
\newunicodechar{₆}{\ensuremath{_6}}
\newunicodechar{₇}{\ensuremath{_7}}
\usepackage[hyphens]{url}
\usepackage[hidelinks]{hyperref}
\title{Revision-Adaptive Patent Classification: Assigning Newly Introduced IPC Symbols without Task-Specific Retraining}
\author{I-Lin Ho, Tsai-Kuo Tu, Yu-Hua Chiang, Chih-Hsien Chou\\[6pt]
\small Patent Administration \& Planning Division, Intellectual Property Office,\\
\small Ministry of Economic Affairs, Taiwan (R.O.C.)}
\date{}

\begin{document}
\maketitle
\begin{abstract}
Revision of the International Patent Classification (IPC) introduces
symbols that fixed-label classifiers cannot directly emit and that
memory-based large language models (LLMs) may not reliably identify. We
evaluate revision-adaptive classification without task-specific
retraining or target-labelled demonstrations. The approach combines two
independent memory-based main-group proposals with navigation of the
current IPC hierarchy, expands eligible descendants of selected main
groups, and assesses cumulative technical scope through core selection
and dual-LLM verification. In a paired evaluation of 320 patents (258
positives and 62 source-scope controls), exact query-symbol recovery for
subdivision revisions increased from 1.78\% (4/225) to 41.33\% (93/225),
a difference of 39.56 percentage points (95\% cluster-bootstrap
confidence interval, 31.75--47.58). Cross-group recovery increased from
0\% to 60.61\%. The expanded candidate space covered 239/258 positive
query symbols (92.64\%) while averaging 675 of 79,350 eligible entries
(99.15\% reduction). Hierarchical navigation uniquely covered 29
positive cases, 21 of which yielded final hits. Of 145 final misses, 121
(83.45\%) were lost between candidate expansion and consolidated core
selection. Control reference disagreement increased from 4.84\% to
51.61\%, and inference costs rose. All final scheme-adaptive outputs
were eligible current-scheme entries and belonged to their original
candidate sets; semantic correctness of additional assignments remains
unverified. These results support revision-aware candidate generation
for patent classification assistance while identifying selective core
assignment and independent expert validation as priorities.

\end{abstract}

\section{Introduction}\label{introduction}

Patent classification supports search, examination and technical
analysis, but the International Patent Classification (IPC) is revised
as technologies evolve. The central challenge studied here is the
assignment of genuinely newly introduced, non-default IPC symbols,
rather than predicting established labels or converting an old
identifier to a new one through a revision concordance. An old source
position may identify a relevant revision scope, but the revision
concordance list (RCL) alone cannot establish which new position applies
to the technical disclosure of an individual patent (WIPO, n.d., 2026b).

A supervised classifier with a fixed pre-revision label vocabulary,
including a BERT-based classification head, cannot directly output a
newly introduced symbol outside that vocabulary (Devlin et al., 2019).
Updating its output space may require new labelled examples or other
adaptations. An unrestricted LLM may generate a new identifier, but its
prior knowledge of the revised scheme cannot be assumed. Providing the
current scheme at inference time removes the fixed-vocabulary obstacle
without requiring task-specific parameter updates. However, the IPC
2026.01 representation used here contains 79,350 eligible classification
and indexing entries at main-group level or deeper. Applying the
complete scheme in a single prompt raises a separate question: how to
distinguish numerous semantically related positions while consistently
interpreting their inherited hierarchical scope. A larger context window
does not itself resolve this discrimination problem. A version-specific
retrieval-augmented generation (RAG) system could make the latest IPC
definitions available at inference time. However, the retrieved scheme
information must remain bounded to avoid a substantial
context-processing and semantic-discrimination burden on the LLM, while
preserving the relevant branches and inherited scope.

The proposed approach uses level-4 IPC main groups as an intermediate
candidate space between the complete scheme and fine-grained LLM
classification. Two independent memory-based models (A and B) propose
candidate main groups, while model C navigates the current scheme from
class to subclass and main group. Their validated and deduplicated
main-group union is expanded directly from the current IPC hierarchy at
inference time. Two complementary mechanisms address taxonomy revision:
where new subgroups occur beneath an existing main group, A or B can
nominate that group without having memorised the new subgroup; where a
relevant main group or upper-level branch is itself new or otherwise
missed, C offers an additional route through explicit current-scheme
choices. A and B assess the resulting bounded set, including eligible
level-5-and-deeper symbols, against patent evidence and cumulative
inherited scope; a local LLM consolidates and adjudicates their outputs.

This study makes three contributions to revision-adaptive patent
classification. First, it defines a revision-specific evaluation using
official concordance provenance, newly introduced reference symbols and
source-scope controls rather than an established-label benchmark.
Second, it evaluates a version-aware, index-free workflow that uses main
groups as an intermediate candidate space and expands their current
descendants without task-specific retraining. Third, it quantifies the
separation between candidate availability and final assignment,
including the incremental coverage associated with hierarchical
navigation, the location of downstream failures and the trade-off
between reference recovery, control disagreement and inference cost. The
contribution lies in the revision-specific assessment of the integrated
workflow, not a claim that its individual components are novel or that
all models lack prior exposure to the new symbols. Fixed-label
BERT-based classification and retrieval-augmented classification
motivate the problem but are not experimental comparators.

\subsection{Research questions}\label{research-questions}

RQ1. How often does the framework assign the correct newly introduced
symbol, and how often does it assign new, non-default targets to
source-scope controls?

RQ2. To what extent does the proposed revision-adaptive framework
improve assignment of newly introduced symbols relative to memory-only
classification, and at what additional inference cost?

RQ3. How well do the candidate paths cover the target main group, what
additional coverage does hierarchical navigation provide beyond the two
memory-based paths, and how do verification outcomes relate to candidate
coverage?

\section{Related work}\label{related-work}

Patent classification research includes supervised prediction,
patent-domain text representations and LLM-based classification.
PatentSBERTa (Bekamiri et al., 2024) illustrates the value of semantic
representations of patent text, and recent work examines hierarchical
reasoning, encoder--LLM performance trade-offs and difficult or
underrepresented categories in patent taxonomies (Jiang et al., 2026;
Emer et al., 2026). The difficulty addressed here is more specific than
ordinary prediction over an established label vocabulary: the current
scheme contains newly introduced positions for which task-specific
annotated examples may not yet be available.

Prior work in World Patent Information identifies two complementary
needs. Kamateri et al. (2023) investigate combining classifiers to
support automatic patent classification; Kamateri et al. (2024) examine
the specialised reasoning involved in examiner classification and the
potential role of AI. These studies motivate combining independent model
proposals and interpreting technical subject matter in its
classification context. Yoshikawa and Krestel (2025) show that
LLM-generated summaries of patent sections can improve classifiers
fine-tuned on patent-category labels. In the present study, a single
shared technical summary instead controls the evidence supplied to the
two experimental workflows, and no task-specific parameter updates are
performed. The research question is how a workflow can assign positions
newly introduced by an IPC revision, rather than how to improve
prediction over an established label space. Thus, these prior approaches
are complementary rather than directly comparable benchmarks.

Retrieval-augmented generation (RAG) uses external text retrieval to
complement a model's parametric knowledge (Lewis et al., 2020). In
patent classification, retrieval may use similar labelled patents (Zheng
et al., 2026) or current label descriptions (Emer et al., 2026). Emer et
al. (2026, Appendix C), for example, retrieve the top 20 CPC subclasses
using an E5 encoder with a 512-token input limit for title-and-abstract
queries. In contrast, the present approach identifies level-4 IPC main
groups and expands their eligible descendants directly from the current
scheme, without individually similarity-ranking subgroup descriptions.
These candidate-generation approaches operate at different hierarchical
levels and are not directly compared here. A revised definition
collection can expose new labels at inference time, even without
examples carrying those labels. However, without a retriever validated
against newly introduced IPC positions or annotated patent-to-label
relevance pairs, directly applying an off-the-shelf retrieval pipeline
may be limited by segmentation of long patent disclosures and loss of
inherited hierarchical meaning. Encoding isolated subgroup titles can
omit necessary ancestor restrictions; encoding complete ancestor chains
or splitting them into passages changes the retrieval granularity and
may introduce redundancy. Similarity-ranked top-K selection may also
omit an applicable branch or subgroup. The practical concern is
therefore not the efficiency of RAG retrieval itself, but the amount and
hierarchical completeness of the scheme information supplied to the
generator. The 77,813 classification entries in IPC 2026.01, even before
auxiliary indexing entries are counted, motivate a bounded
candidate-generation strategy.

These challenges do not imply that RAG is infeasible. Input-length
restrictions are encoder-specific: the original BERT used sequences of
up to 512 tokens, whereas M3-Embedding supports up to 8,192 tokens
(Devlin et al., 2019; Chen et al., 2024). Hierarchy-aware retrieval
methods may address some of these concerns (Elmi, 2026). For the present
revision-defined setting, we instead choose index-free hierarchical
navigation as a practical operational reference approach for future
comparison with retrieval-based pipelines. Explicit parent--child
choices locate candidate main groups, after which eligible descendants
are expanded without individual top-K subgroup ranking. This approach
avoids reliance on a vector index but remains susceptible to early
branch-selection errors and additional inference cost. No direct RAG
comparison or superiority claim is made.

Research on emerging descriptors in other taxonomies offers a related
perspective: label descriptions can precede a stable supply of labelled
documents. WeakMeSH (Mylonas et al., 2023) addresses emerging biomedical
subject headings using weak supervision. For scientific documents,
Tabatabaei et al. (2025) motivate zero-shot hierarchical classification
with large language models by frequent taxonomy changes that make
repeated retraining and re-annotation impractical; they combine
dense-retrieval prefiltering with LLM selection, but do not report a
separate evaluation of newly added labels. The present task differs in
its use of official patent revision records, patent-specific evidence
and a structured evaluation with source-scope controls, without
task-specific training on labelled cases.

\section{Revision-defined evaluation
cohort}\label{revision-defined-evaluation-cohort}

The formal evaluation comprises 320 English-language EP or WO
publications dated 7 January to 25 November 2026: 258 positives (225
subdivision and 33 cross-group) and 62 source-scope controls. Table 1
summarises the analysed cohort across five subdivision main groups and
one cross-group destination. The positives cover 89 distinct query
symbols (85 subdivision and four cross-group). Publication numbers and
family identifiers are unique according to the protocol. The paired
evaluation uses completed formal cases; a separate pilot cohort is
excluded from formal estimates.

\noindent\textbf{Table 1.} Composition of the analysed experimental cohort.
\nopagebreak
\begin{longtable}[]{@{}
  >{\raggedright\arraybackslash}p{(\columnwidth - 8\tabcolsep) * \real{0.2077}}
  >{\raggedright\arraybackslash}p{(\columnwidth - 8\tabcolsep) * \real{0.2536}}
  >{\raggedright\arraybackslash}p{(\columnwidth - 8\tabcolsep) * \real{0.1848}}
  >{\raggedright\arraybackslash}p{(\columnwidth - 8\tabcolsep) * \real{0.1769}}
  >{\raggedright\arraybackslash}p{(\columnwidth - 8\tabcolsep) * \real{0.1769}}@{}}
\toprule\noalign{}
\begin{minipage}[b]{\linewidth}\raggedright
\textbf{Main group}
\end{minipage} & \begin{minipage}[b]{\linewidth}\raggedright
\textbf{Revision type}
\end{minipage} & \begin{minipage}[b]{\linewidth}\raggedright
\textbf{Positives}
\end{minipage} & \begin{minipage}[b]{\linewidth}\raggedright
\textbf{Controls}
\end{minipage} & \begin{minipage}[b]{\linewidth}\raggedright
\textbf{Total}
\end{minipage} \\
\midrule\noalign{}
\endhead
\bottomrule\noalign{}
\endlastfoot
A61L 2/00 & Subdivision & 28 & 14 & 42 \\
C07K 16/00 & Subdivision & 50 & 19 & 69 \\
H02J 7/00 & Subdivision & 85 & 16 & 101 \\
H02J 13/00 & Subdivision & 34 & 3 & 37 \\
H05K 3/00 & Subdivision & 28 & 8 & 36 \\
G06T 12/00 & Cross-group & 33 & 2 & 35 \\
Formal total & & 258 & 62 & 320 \\
Pilot (excluded) & & 18 & 4 & 22 \\
\end{longtable}

\subsection{Reference labels and
controls}\label{reference-labels-and-controls}

For each positive, q denotes the newly introduced query symbol used for
selection. Y denotes the recorded set of newly introduced, non-default
symbols in the relevant main group assigned to that patent in the
reference metadata; q belongs to Y. Subdivision cases involve new
positions within an existing main-group scope; cross-group cases involve
new positions in a different destination main group. Both strata
evaluate genuinely new target identifiers, not simple replacement of one
identifier by another. Controls have a recorded retained source symbol
but none of the case-specific non-default targets derived from the RCL;
for cross-group controls, these include new positions in the destination
main group. A publication date does not establish the date at which a
symbol was assigned.

Reference metadata for the experimental cohort were checked against the
supplied bibliographic XML (IPC classification fields, not CPC) and the
new-entry selection workbook. Every positive query belongs to its
recorded Y; Y equals the intersection of recorded IPC assignments and
non-default new entries in the relevant main group. Each control has the
recorded source symbol but none of its case-specific non-default
targets. In the final audit, all 89 distinct formal positive query
symbols matched selection-workbook entries marked both absent from the
previous IPC version and non-default, with recorded RCL sources derived
from WIPO's ipc\_concordancelist\_20260101.zip (WIPO, 2026b); all 89
were found in the frozen IPC 2026.01 scheme. The old-version status
follows the recorded workbook verification rather than a separate
re-comparison of the complete old master file; the RCL mapping
establishes revision provenance, not by itself the novelty of a symbol.
Office classifications are incomplete and potentially revisable; absence
of a symbol is not definitive evidence of semantic error, and this
enriched cohort does not estimate population-wide accuracy or global
precision/F1.

\subsection{Leakage prevention}\label{leakage-prevention}

The batch reader extracts English title, abstract, claims and
description from EPO XML, excluding bibliographic classification fields,
family and publication identifiers, and citation fields. It removes
docket/client-reference lines and occurrences matching the case's own
publication number in claims and description. The manifest, q, Y and RCL
evaluation mappings remain outside model prompts; no patent lookup is
requested. Text may nevertheless contain identifying or classification
information, and prior model exposure cannot be excluded.

\section{Method}\label{method}

\subsection{Overview}\label{overview}

Fig. 1 contrasts the paired workflows. Both arms use the same technical
summary, but G0 intersects separate memory-based proposals (up to three
main groups per model). G2 proposes candidate main groups through A and
B, adds current-scheme hierarchical navigation by C, and expands the
level-4 candidate branches to expose eligible current-scheme entries,
including newly introduced subgroups. The diagram distinguishes the
final Step 7 prediction from the diagnostic Step 6 result and program
intersection audit.

The key methodological feature is the use of level-4 IPC main groups as
an intermediate candidate space. Instead of requiring an LLM to identify
a newly introduced symbol directly from the entire scheme, the framework
first discovers relevant main groups through A, B and C, then
dynamically exposes their eligible descendants to LLM-based semantic
assessment. Two complementary revision scenarios illustrate this design.
The multistage design addresses two distinct requirements: (i) assessing
a subgroup within the cumulative scope of its superior classification
positions rather than matching its isolated title; and (ii) restricting
fine-grained assessment to the current descendants of selected level-4
main groups. A and B may mention finer symbols, but these are normalised
to level 4 for candidate generation. C explicitly explores the current
class, subclass and main-group hierarchy, providing a route to new or
otherwise missed branches. In the evaluated implementation, the
fine-grained definition input starts at the selected main groups (level
4); Section, Class and Subclass titles are not separately supplied in
Stage II. The expansion is performed at inference time against the
selected scheme version, yielding a mean of approximately 675 entries
per case rather than 79,350. This reduces the scheme information
presented for fine-grained assessment, not necessarily total inference
cost.

Existing main group with newly introduced subgroups. An initial
memory-based proposal from A or B need only identify the relevant
existing main group. The deterministic expansion then includes its
eligible newly introduced level-5-and-deeper descendants from the
current IPC hierarchy. Thus the final classifier can consider a new
symbol that was not explicitly named in its initial proposal.

New or otherwise missed main-group branch. If a relevant main group or
its upper-level branch is newly introduced or otherwise missed by A and
B, C navigates explicit class, subclass and main-group choices from the
current scheme. This route supplements rather than replaces memory-based
discovery. Both mechanisms feed the same expansion of selected branches,
and neither guarantees target coverage. A and B receive group and
subgroup titles and their dot-indicated hierarchy for cumulative scope
assessment; eligible descendants are not selected by individual
similarity-ranked top-K retrieval.

\begin{figure}[p]
\centering
\makebox[\textwidth][c]{\includegraphics[width=7in]{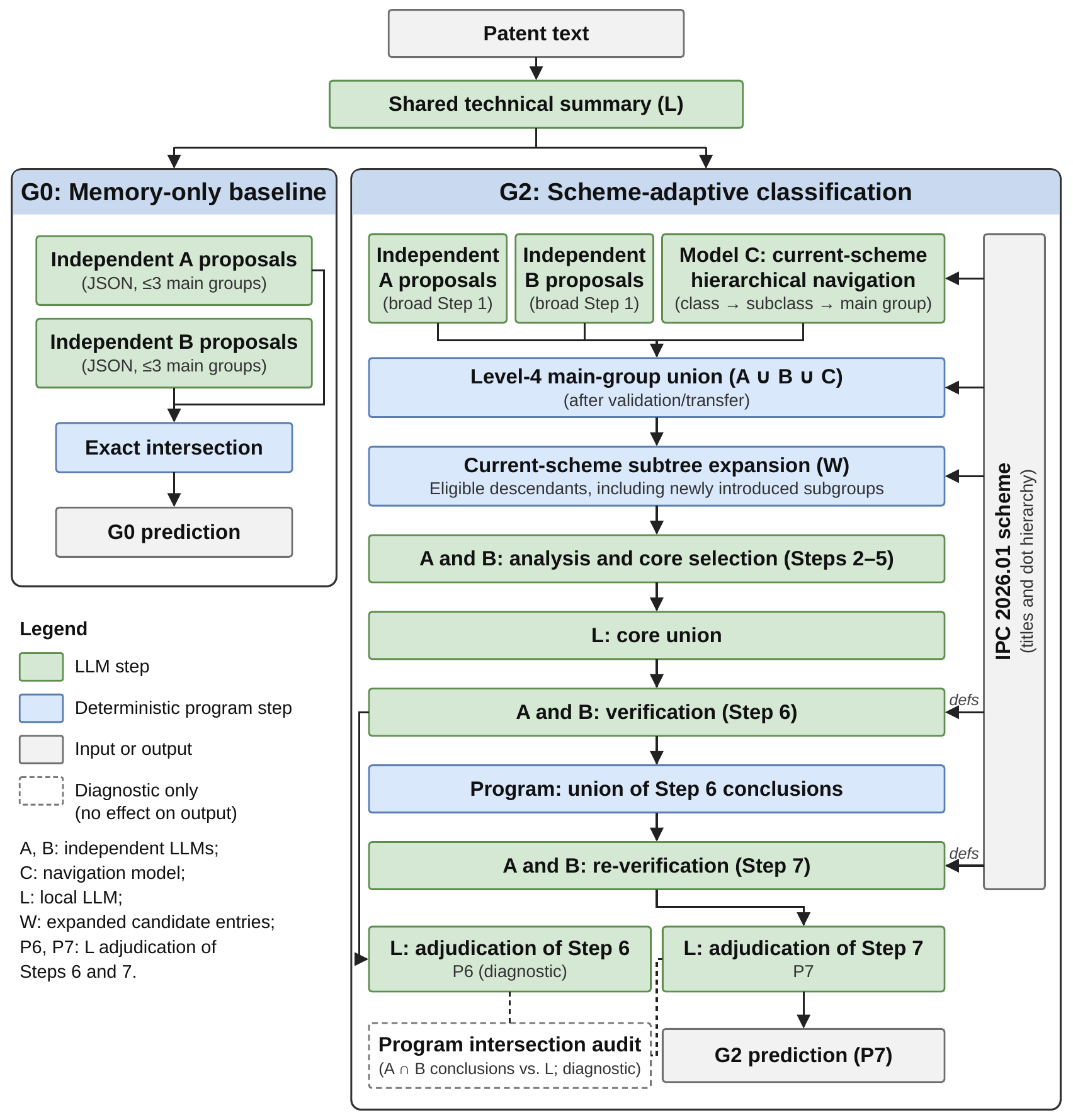}}
\caption{Workflow of the memory-only baseline (G0) and
scheme-adaptive procedure (G2). Both arms share the technical summary
generated by local model L but make separate initial proposals. G2
combines validated level-4 main groups from A, B and C and
deterministically expands their eligible descendants in IPC 2026.01,
including newly introduced subgroups. A and B then perform cumulative
scope assessment and verification; the final prediction is L's
adjudication of Step 7 (P7). P6 and the program intersection audit are
diagnostic and do not alter the output.}
\label{fig:workflow}
\end{figure}

\noindent\textbf{Table 2.} Model roles and workflow.
\nopagebreak
\begin{longtable}[]{@{}
  >{\raggedright\arraybackslash}p{(\columnwidth - 2\tabcolsep) * \real{0.2844}}
  >{\raggedright\arraybackslash}p{(\columnwidth - 2\tabcolsep) * \real{0.7156}}@{}}
\toprule\noalign{}
\begin{minipage}[b]{\linewidth}\raggedright
\textbf{Role}
\end{minipage} & \begin{minipage}[b]{\linewidth}\raggedright
\textbf{Function in exp-1.2}
\end{minipage} \\
\midrule\noalign{}
\endhead
\bottomrule\noalign{}
\endlastfoot
L (Ollama) & qwen4:35b-a3b-q4\_K\_M; shared technical summary, core
union and per-round adjudication. \\
A & claude-sonnet-5-5 (Claude CLI); independent G0 proposal and G2
analysis/verification. \\
B & gemini-3-flash-preview (Gemini CLI); same independent duties as
A. \\
C (Ollama) & qwen4:35b-a3b-q4\_K\_M; hierarchical navigation and final
candidate-group screening. \\
Deterministic code & Normalise, resolve transfers, validate candidate
groups, expand subtrees, union Step 6 conclusions and audit agreement;
G0 exact intersection. \\
\end{longtable}

Table 2 identifies the four functional roles. A and B provide
independent inference and verification, C performs current-scheme
navigation, and L prepares the shared summary and adjudicates outputs. L
and C use the same local model in distinct roles. Table 3 summarises the
evaluated exp-1.2 sequence; the operative prompts and configuration are
retained with the experimental records.

\noindent\textbf{Table 3.} Summary of the experimental workflows (G0 and G2).
\nopagebreak
\begin{longtable}[]{@{}
  >{\raggedright\arraybackslash}p{(\columnwidth - 2\tabcolsep) * \real{0.2462}}
  >{\raggedright\arraybackslash}p{(\columnwidth - 2\tabcolsep) * \real{0.7538}}@{}}
\toprule\noalign{}
\begin{minipage}[b]{\linewidth}\raggedright
\textbf{Step}
\end{minipage} & \begin{minipage}[b]{\linewidth}\raggedright
\textbf{Operation}
\end{minipage} \\
\midrule\noalign{}
\endhead
\bottomrule\noalign{}
\endlastfoot
Shared input & Patent text → cached technical summary; separate
arm-specific A/B calls \\
G0 baseline & A/B JSON proposals → normalised exact intersection
(G0.P) \\
G2 Stage I & Separate A/B broad memory proposals; C branch-wise class →
subclass → main group → final selection \\
Group union and expansion & Resolve transfers; valid group union;
depth-limited classification/indexing subtrees (W) \\
G2 Stage II & A/B Steps 2--5 → L core union → A/B Step 6 → program union
→ A/B Step 7 \\
G2 final decision & L adjudicates each round independently; audit
program intersections; G2.P = P₇, or empty if Step 7 not run. \\
\end{longtable}

\subsection{Pre-processing}\label{pre-processing}

L creates a shared English technical summary and identifies distinct
IPC-relevant technical themes from the patent title, abstract, claims
and description, without generating IPC symbols or inferring undisclosed
features. These themes provide the technical basis for subsequent
classification along four dimensions: (i) physical entities, materials
and structures; (ii) core functions and operating principles; (iii)
manufacturing, processing and treatment methods; and (iv) uses that
impose substantive technical constraints. The same cached summary and
technical themes are supplied to both experimental arms. The description
may be shortened to accommodate the input budget.

\subsection{Stage I: candidate main-group
discovery}\label{stage-i-candidate-main-group-discovery}

G0 and G2 use the same cached summary but separately invoke A and B. G0
uses the English JSON Stage I prompt with indexing codes requested in a
separate field when enabled. Indexing codes do not count toward the
three-group cap but are merged into the symbol sets that are
intersected, so G0.P may contain indexing entries. The program caps
classification main-group proposals at three and intersects the
normalised A/B symbols without filtering invalid symbols or applying
transfers; the scheme is consulted to separate indexing from
classification proposals and log validity. G2 instead uses independent
Chinese web-workflow Step 1 prompts for broad multidimensional candidate
discovery. Each prompt examines the shared technical evidence along the
four dimensions described in Section 4.2. The dimensions encourage
coverage of independently disclosed technical contributions without
requiring a classification for every dimension. The free-text outputs
are parsed for mentioned full and main-group identifiers, including
potentially incidental mentions. Only identifiers written to at least
main-group level (with a slash) are extracted; subclass-only mentions
are ignored. G2 has no three-main-group cap for A or B. Validated or
transferred identifiers are normalised to their corresponding main
groups (level 4), which enter the G2 candidate pool.

C first selects up to cTop classes from the usable level-2 list across
the scheme. Related-class rules expand the retained classes: B20--B39
add B23; C01--C14 add C09; D01--D07 add D06; F01--F04 add F03; H01--H05
add H05 and H10. For each retained available class, C selects up to
cLevel subclasses; for each selected subclass, C selects up to cLevel
non-indexing main groups. The program retains returned identifiers
present in the offered list, deduplicates them and caps them in
model-output order. After merging and deduplication, if the number of
main groups exceeds cTop, a final LLM selection reduces the set to cTop.
The recorded settings are cTop = 4 and cLevel = 2. The call count
depends on retained branches. No vector retrieval or retrieval fallback
is used in navigation mode.

Let A and B denote the valid post-transfer G2 main-group sets and C the
final navigation main-group set. The deduplicated union G = A ∪ B ∪ C is
the intermediate level-4 candidate space, defining the branches to be
expanded; membership and provenance are logged. Using the current
hierarchy to supplement memory-based discovery is particularly relevant
when the target branch is unfamiliar to A or B. The combination cannot
guarantee target coverage.

\subsection{Stage II: current-scheme expansion and hierarchical
semantic
verification}\label{stage-ii-current-scheme-expansion-and-hierarchical-semantic-verification}

Each selected main group is expanded by traversing the official tree,
excluding deleted (amendment D) entries and their descendants, and
retaining valid full-length identifiers from level 4 through level 15
(depth ≤ 11 relative to main group). Indexing entries (I) are distinct
from classification entries (K). When enabled, the program additionally
expands valid indexing main groups of the selected subclasses and valid
indexing main groups corresponding to A/B indexing proposals. Let I(G)
denote auxiliary indexing groups and D(g) the eligible depth-limited
subtree under g. W is the deduplicated union of D(g) for g in G ∪ I(G);
W\_C is the corresponding expansion from C alone, including indexing
groups in its selected subclasses. M = \textbar W\textbar{} and N is the
count of all eligible entries at level 4 or deeper (not depth-limited).
Indexing entries are auxiliary outputs, not new classification reference
targets. The resulting W is supplied at inference time as the bounded
scheme representation for subsequent LLM semantic analysis. It includes
eligible newly introduced level-5-or-deeper symbols within selected
level-4 main groups, even if none of the initial proposals names the
exact new symbol. The size of each subtree varies with the scheme; no
separate top-K subgroup cutoff is imposed.

The analysis prompt supplies main-group and subgroup codes, titles and
dot-indicated depth with the shared technical summary and themes. Later
stages receive the shared technical summary and relevant scheme data
rather than the model's own earlier responses. The prompt distinguishes
broad candidate discovery from strict confirmation: the former considers
independent dimensions of structure/materials, function and operating
principle, manufacturing or processing, and technically limiting use;
the latter evaluates complete technical meaning rather than keyword
similarity. Following the WIPO Guide to the International Patent
Classification, parent--child relations are determined by dot-indicated
indentation rather than symbol numbering, and subgroup scope is
interpreted within its superior classification positions (WIPO, 2026a,
paras. 26--27, 72--74). Accordingly, the prompt requires every
applicable ancestor constraint and the subgroup's own additional
limitation to be satisfied. The introduction of new subgroups may reduce
the specific classification scope of a parent group while leaving its
overall scope unchanged (WIPO, 2026a, para. 74bis). This distinction
motivates assessment against the current scheme. Explicitly disclosed or
technically necessary inherent features support assignment; merely
common characteristics, unsupported assumptions and missing ancestor
definitions do not. The deepest sufficiently supported position is
preferred, with fallback to the nearest supported ancestor, removal of
redundant ancestors, and retention of independent substantiated
technical contributions across branches. Supplied special applicability
or priority rules take precedence where available. The provided
representation includes the level-4-and-deeper titles and dot hierarchy,
not separate level-1--3 titles or all official notes, references and
full definitions. In the official hierarchy, a subgroup title must be
interpreted in its superior scope. The verification instruction seeks
consistency with the ancestor constraints available within each supplied
subtree; interpretation of higher-level scope not explicitly supplied
may rely on model knowledge. Full compliance with the official hierarchy
cannot therefore be guaranteed.

A and B independently execute Steps 2--5: establish hierarchy and
cumulative scope, remove inapplicable or unsupported positions,
reconstruct effective definitions, and select core classifications. The
core-selection instruction prioritises the principal technical object,
means, operating principle and substantive intended use, while retaining
independently supported technical contributions and excluding merely
ancillary or background aspects. Local model L consolidates the union of
selected core symbols. In Step 6, A and B verify each proposed symbol
against refreshed main-group subtree definitions and the available
inherited constraints, allowing fallback to a supported ancestor. The
program unions the parsed conclusions and submits them to Step 7, which
repeats verification with an additional instruction to use semantic
understanding and ordinary technical knowledge rather than keyword
matching. L adjudicates each round separately, giving P₆ and P₇; the
program independently audits the exact intersection of A/B conclusions.
The primary prediction is P = P₇. No subsequent core/non-core filter was
applied to the reported results, and the final output is not
programmatically constrained to W or to the exact program intersection.
The prompts require the models to identify supporting technical features
from the shared summary and relate them to the applicable classification
scope. These model-reported explanations facilitate human review but do
not constitute independently validated evidence attribution. Original
patent passages or paragraph identifiers were not required for every
assignment.

\subsection{Scheme validity and revision
concordances}\label{scheme-validity-and-revision-concordances}

G2 checks the validity of extracted identifiers and their main groups
against the target version and, where needed, follows explicit transfer
notes for candidate resolution. A valid original main group may be
retained when no valid transferred group can be resolved; invalid groups
are rejected. This is a candidate-normalisation safeguard rather than
the task evaluated here. RCL source-to-target mappings are used for
cohort construction and evaluation, not as inference prompts. Final
new-symbol assignment therefore depends on candidate discovery, the
current scheme and technical scope assessment rather than automatic
source-to-target substitution. G0 does not apply transfers or filter
final results by scheme validity.

\section{Experimental design and statistical
analysis}\label{experimental-design-and-statistical-analysis}

Both arms use the same technical summary but make separate A/B initial
calls. G0 intersects capped, memory-based JSON proposals; G2
independently discovers broader candidates, adds navigation by C,
expands current-scheme branches, and performs dual verification with
local-LLM adjudication. G0 is a memory-only proposal baseline with
deterministic intersection, not a matched-compute or strong scheme-aware
baseline. The comparison evaluates two complete workflows on the same
320 patents: it does not isolate scheme access, navigation, prompts,
candidate caps, combination rules or additional inference. BERT, RAG,
exhaustive whole-scheme prompting, scheme-aware single-pass assignment
and C-only navigation are not experimental arms. Differences should
therefore be interpreted at workflow level.

\subsection{Scheme and model
configuration}\label{scheme-and-model-configuration}

The recorded model identifiers are claude-sonnet-5-5 (A),
gemini-3-flash-preview (B), and qwen4:35b-a3b-q4\_K\_M (L and C), as
configured in exp-1.2. Prompts, settings, model identifiers and the
configuration fingerprint are retained in the archived experiment
records. These identifiers describe the recorded configuration; a
mutable service alias alone does not establish an immutable model
snapshot.

Navigation uses cTop = 4 and cLevel = 2; G0 alone has the
three-main-group cap. Indexing and transfer handling are enabled. The
local-model temperature, seed and context size are 0.2, 42 and 65,536,
respectively. The recorded sampling overrides apply to the local model
interface. No retrieval index is used.

The frozen scheme is IPC 2026.01 (version 20260101; WIPO, 2026b). The
scheme hash matches the archived configuration. The independent tree
audit identifies 79,350 eligible entries at level 4 or deeper: 77,813
classification entries and 1,537 indexing entries, excluding deleted
positions and their descendants.

\subsection{Evaluation measures and statistical
analysis}\label{evaluation-measures-and-statistical-analysis}

\noindent\textbf{Table 4.} Evaluation measures and intended denominators.
\nopagebreak
\begin{longtable}[]{@{}
  >{\raggedright\arraybackslash}p{(\columnwidth - 2\tabcolsep) * \real{0.2537}}
  >{\raggedright\arraybackslash}p{(\columnwidth - 2\tabcolsep) * \real{0.7463}}@{}}
\toprule\noalign{}
\begin{minipage}[b]{\linewidth}\raggedright
\textbf{Endpoint}
\end{minipage} & \begin{minipage}[b]{\linewidth}\raggedright
\textbf{Definition / denominator}
\end{minipage} \\
\midrule\noalign{}
\endhead
\bottomrule\noalign{}
\endlastfoot
Primary (RQ1, RQ2) & Exact query-symbol hit on the 225 subdivision
positives; paired G2 − G0 difference. \\
Cross-group and pooled & Exact query-symbol hit in cross-group and
pooled positive strata. \\
Multi-label & Any hit; mean per-case recall; micro recall across
reference assignments. \\
Control reference disagreement & Any prediction in the case-specific
non-default RCL target set. \\
Stage I (RQ3) & Target-main-group membership in A, B, C and unions;
exact q membership in W and W\_C; C-only incremental coverage. \\
Cost & N, \textbar W\textbar{} and reduction; calls, tokens, summed call
time and output cardinality. \\
Verification audit & Step 6/7 outcomes and agreement with program
intersection; scheme validity and original W membership. \\
\end{longtable}

Table 4 defines the revision-specific endpoints and denominators,
distinguishing reference recovery, control reference disagreement and
process diagnostics. The primary endpoint is exact query-symbol
assignment on the 225 subdivision positives; cross-group and pooled
estimates are supplementary. All comparative measures use the paired
completed formal cases in Table 1. Paired differences are expressed in
percentage points, with 95\% percentile intervals from 10,000
query-symbol-cluster bootstrap resamples stratified by main group,
preserving pairs (seed 20261222). Exact McNemar tests are supplementary
and unadjusted for clustering. Query-symbol and group macro rates
complement pooled estimates. The primary G2 prediction is the unfiltered
Step 7 adjudication result; prior outcome inspection limits confirmatory
interpretation.

The final CSV, archived case records, reference labels and frozen scheme
were reconciled. Candidate diagnostics assess main-group coverage and
exact q membership in W and W\_C, core selection, Step 6 and Step 7
outcomes, and agreement with the exact program intersection. For scheme
and candidate membership, emitted identifiers are normalised to the
scheme's fixed-length representation (main-group digits left-padded,
subgroup digits right-padded; whitespace ignored). Validity refers to
membership in the eligible IPC scheme, not semantic appropriateness.
Exact query hits retain the prespecified string-matching rule; the
canonical representation yields the same q-hit counts in completed
cases. For the provenance analysis, each final case-symbol assignment
was mapped to its main group in the recorded expansion provenance; a
group was C-only if C was its sole proposing path. Auxiliary indexing
assignments without a recorded A/B/C group provenance were counted in
the total but not classified as C-only.

\section{Results}\label{results}

The formal evaluation includes 225 subdivision positives, 33 cross-group
positives and 62 source-scope controls. Table 5 presents query-symbol
hits and supplementary reference-based performance measures.

\noindent\textbf{Table 5.} Formal evaluation endpoints (320 paired cases).
\nopagebreak
\begin{longtable}[]{@{}
  >{\raggedright\arraybackslash}p{(\columnwidth - 4\tabcolsep) * \real{0.5231}}
  >{\raggedright\arraybackslash}p{(\columnwidth - 4\tabcolsep) * \real{0.2382}}
  >{\raggedright\arraybackslash}p{(\columnwidth - 4\tabcolsep) * \real{0.2387}}@{}}
\toprule\noalign{}
\begin{minipage}[b]{\linewidth}\raggedright
\textbf{Measure}
\end{minipage} & \begin{minipage}[b]{\linewidth}\raggedright
\textbf{G0}
\end{minipage} & \begin{minipage}[b]{\linewidth}\raggedright
\textbf{G2 (Step 7)}
\end{minipage} \\
\midrule\noalign{}
\endhead
\bottomrule\noalign{}
\endlastfoot
Subdivision query hits (n = 225) & 4 (1.78\%) & 93 (41.33\%) \\
Cross-group query hits (n = 33) & 0 (0.00\%) & 20 (60.61\%) \\
All positive query hits (n = 258) & 4 (1.55\%) & 113 (43.80\%) \\
Any new reference hit (n = 258) & 6 (2.33\%) & 137 (53.10\%) \\
Mean per-case recall (n = 258) & 1.84\% & 44.07\% \\
Micro recall (431 assignments) & 6 (1.39\%) & 162 (37.59\%) \\
Control reference disagreement (n = 62) & 3 (4.84\%) & 32 (51.61\%) \\
\end{longtable}

\subsection{RQ1: new-symbol hits and control reference
disagreement}\label{rq1-new-symbol-hits-and-control-reference-disagreement}

On the primary endpoint of genuinely newly introduced subdivision
symbols, G2 hit 93/225 (41.33\%) versus 4/225 (1.78\%) for G0. This
shows that current-scheme candidates can support new-symbol assignment
even when the conventional memory-only workflow rarely returns the exact
new identifier. In the cross-group stratum, G2 hit 20/33 (60.61\%) and
G0 hit none. Across all 258 positives, query hits increased from 1.55\%
(4/258) to 43.80\% (113/258); any-reference hits and multi-label recall
also improved (Table 5). These are revision-specific reference recovery
measures, not global classification accuracy.

\noindent\textbf{Table 6.} Query hits and target main-group coverage among completed
positives.
\nopagebreak
\begin{longtable}[]{@{}
  >{\raggedright\arraybackslash}p{(\columnwidth - 8\tabcolsep) * \real{0.2536}}
  >{\raggedright\arraybackslash}p{(\columnwidth - 8\tabcolsep) * \real{0.1541}}
  >{\raggedright\arraybackslash}p{(\columnwidth - 8\tabcolsep) * \real{0.1767}}
  >{\raggedright\arraybackslash}p{(\columnwidth - 8\tabcolsep) * \real{0.1769}}
  >{\raggedright\arraybackslash}p{(\columnwidth - 8\tabcolsep) * \real{0.2387}}@{}}
\toprule\noalign{}
\begin{minipage}[b]{\linewidth}\raggedright
\textbf{Main group}
\end{minipage} & \begin{minipage}[b]{\linewidth}\raggedright
\textbf{Cases}
\end{minipage} & \begin{minipage}[b]{\linewidth}\raggedright
\textbf{G0 hits}
\end{minipage} & \begin{minipage}[b]{\linewidth}\raggedright
\textbf{G2 hits}
\end{minipage} & \begin{minipage}[b]{\linewidth}\raggedright
\textbf{G2 coverage}
\end{minipage} \\
\midrule\noalign{}
\endhead
\bottomrule\noalign{}
\endlastfoot
A61L 2/00 & 28 & 2 (7.14\%) & 18 (64.29\%) & 27 (96.43\%) \\
C07K 16/00 & 50 & 1 (2.00\%) & 28 (56.00\%) & 47 (94.00\%) \\
H02J 7/00 & 85 & 0 (0.00\%) & 28 (32.94\%) & 84 (98.82\%) \\
H02J 13/00 & 34 & 0 (0.00\%) & 8 (23.53\%) & 27 (79.41\%) \\
H05K 3/00 & 28 & 1 (3.57\%) & 11 (39.29\%) & 28 (100\%) \\
G06T 12/00 & 33 & 0 (0.00\%) & 20 (60.61\%) & 26 (78.79\%) \\
Total & 258 & 4 (1.55\%) & 113 (43.80\%) & 239 (92.64\%) \\
\end{longtable}

As shown in Table 6, all six technical strata showed increased query-hit
rates. A61L 2/00 achieved 64.29\%, whereas H02J 13/00 achieved 23.53\%.
Across the positive cohort, query-symbol-macro hit rates were 1.39\% for
G0 and 37.93\% for G2, and group-macro rates were 2.12\% and 46.11\%,
respectively. The comparison also highlights the separation between
branch coverage and exact assignment: for H02J 7/00, coverage reached
98.82\% but query hits reached only 32.94\%. The variation cautions
against extrapolating a pooled result to all IPC technologies.

The control endpoint in Table 5 shows that source-scope control
reference disagreement increased from 3/62 (4.84\%) to 32/62 (51.61\%).
G2 recovered more reference labels but also produced more control
reference disagreements. These are not established semantic false
positives because office classifications may be incomplete.

\subsection{RQ2: paired comparison and inference
cost}\label{rq2-paired-comparison-and-inference-cost}

In the subdivision cohort, 4 cases were hit by both arms, 89 by G2 only,
none by G0 only, and 132 by neither. The absolute difference was 39.56
percentage points (95\% cluster-bootstrap CI, 31.75--47.58; 85
query-symbol clusters); the supplementary exact McNemar test gave p
\textless{} 0.001. For pooled positives the difference was 42.25
percentage points (95\% cluster-bootstrap CI, 34.40--50.00). These
intervals quantify within-cohort variation rather than independent
confirmatory evidence.

\noindent\textbf{Table 7.} Mean standalone-equivalent inference cost per completed formal
case (n = 320).
\nopagebreak
\begin{longtable}[]{@{}
  >{\raggedright\arraybackslash}p{(\columnwidth - 6\tabcolsep) * \real{0.3845}}
  >{\raggedright\arraybackslash}p{(\columnwidth - 6\tabcolsep) * \real{0.1924}}
  >{\raggedright\arraybackslash}p{(\columnwidth - 6\tabcolsep) * \real{0.1923}}
  >{\raggedright\arraybackslash}p{(\columnwidth - 6\tabcolsep) * \real{0.2308}}@{}}
\toprule\noalign{}
\begin{minipage}[b]{\linewidth}\raggedright
\textbf{Measure}
\end{minipage} & \begin{minipage}[b]{\linewidth}\raggedright
\textbf{G0}
\end{minipage} & \begin{minipage}[b]{\linewidth}\raggedright
\textbf{G2}
\end{minipage} & \begin{minipage}[b]{\linewidth}\raggedright
\textbf{G2/G0}
\end{minipage} \\
\midrule\noalign{}
\endhead
\bottomrule\noalign{}
\endlastfoot
Model calls & 3.13 & 28.54 & 9.13 \\
Input tokens & 32,103 & 177,778 & 5.54 \\
Output tokens & 1,357 & 36,212 & 26.69 \\
Total tokens & 33,460 & 213,990 & 6.40 \\
Summed call time (s) & 176.68 & 620.73 & 3.51 \\
Output symbols & 5.03 & 8.33 & 1.65 \\
\end{longtable}

Table 7 reports model calls, token consumption, summed call time and
emitted symbols. Each arm's cost includes the shared summary for
standalone-equivalent comparison; actual batch execution shares it.
Summed call time is not wall-clock latency. The mean number of emitted
symbols rose from 5.03 to 8.33 per case; model calls increased from 3.13
to 28.54, total token use by approximately 6.4-fold and summed call time
by 3.51-fold. Despite the reduction in the scheme candidate space, the
multistage procedure is computationally more expensive than memory-only
assignment.

\subsection{RQ3: navigation and candidate
coverage}\label{rq3-navigation-and-candidate-coverage}

\noindent\textbf{Table 8.} Candidate main-group coverage among 258 completed positives.
\nopagebreak
\begin{longtable}[]{@{}
  >{\raggedright\arraybackslash}p{(\columnwidth - 4\tabcolsep) * \real{0.4921}}
  >{\raggedright\arraybackslash}p{(\columnwidth - 4\tabcolsep) * \real{0.2464}}
  >{\raggedright\arraybackslash}p{(\columnwidth - 4\tabcolsep) * \real{0.2615}}@{}}
\toprule\noalign{}
\begin{minipage}[b]{\linewidth}\raggedright
\textbf{Path or set}
\end{minipage} & \begin{minipage}[b]{\linewidth}\raggedright
\textbf{Covered cases}
\end{minipage} & \begin{minipage}[b]{\linewidth}\raggedright
\textbf{Coverage}
\end{minipage} \\
\midrule\noalign{}
\endhead
\bottomrule\noalign{}
\endlastfoot
A (G2 memory proposals) & 209 & 81.01\% \\
B (G2 memory proposals) & 176 & 68.22\% \\
C (hierarchical navigation) & 176 & 68.22\% \\
A ∪ B & 210 & 81.40\% \\
A ∪ B ∪ C & 239 & 92.64\% \\
C-only incremental coverage & 29 & 11.24\% \\
\end{longtable}

Table 8 shows that adding C increased target main-group coverage from
81.40\% (A ∪ B) to 92.64\% (A ∪ B ∪ C), an increment of 11.24 percentage
points. Across 320 completed formal cases, W contained a mean of 674.88
entries compared with N = 79,350, a mean reduction of 99.15\%. Among 258
completed positives, the group union covered 239 and exact q membership
in W was also 239; W\_C covered 176. Of the 239 covered cases, 113
(47.28\%) yielded a final query hit, compared with none of the 19
uncovered cases. C uniquely covered 29 cases beyond A ∪ B, of which 21
yielded final hits (20 in G06T 12/00 and one in H02J 13/00). In the
cross-group stratum, neither A nor B covered the target main group,
whereas C covered 26/33. This establishes incremental candidate coverage
rather than the causal effect of removing or adding C. The 674.88-entry
mean refers to the entire expanded candidate set per case, including
main groups and eligible indexing entries, rather than the size of any
single selected main-group subtree.

To assess whether navigation contributed to control reference
disagreement, final G2 symbols were traced to the recorded provenance of
their main groups. Only 70 of 2,664 final case-symbol assignments
(2.63\%) originated from main groups proposed solely by C; 65 auxiliary
indexing assignments without A/B/C main-group provenance were included
in the denominator but not counted as C-only. Among positives, the 21
query-symbol hits reached through C-only groups comprised 20 G06T 12/00
cases and one H02J 13/00 case. Only one of the 32 controls with
reference disagreement (3.13\%; G06T 12/00) included a
reference-disagreeing target from a C-only group, accounting for one of
46 new-target assignments in controls. Navigation added target coverage,
particularly for the cross-group revision, while C-only candidates
accounted for only a small share of observed control reference
disagreement. This provenance analysis is descriptive and does not
establish how outcomes would change if C were removed; an ablation would
be required for causal attribution.

Step 6 hit 111/258 completed positives (43.02\%); Step 7 hit 113/258
(43.80\%), gaining three hits and losing one. Micro recall increased
from 157/431 (36.43\%) to 162/431 (37.59\%). Step 7 changed the output
set in 157/320 completed formal cases, while agreement with the exact
program intersection fell from 281/320 (87.81\%) to 276/320 (86.25\%);
canonical identifier normalisation did not alter these counts.
Re-verification had only a modest net effect on query hits.

All 2,664 G2 final case-symbol assignments across 320 completed cases
were eligible entries in the frozen IPC scheme, including 65 indexing
assignments, and all were members of their original W. By contrast, 675
of 1,610 G0 emitted assignments (41.93\%) were absent from the eligible
target scheme, affecting 201 cases (62.81\%). These are
scheme-membership results, not semantic precision estimates. Although
the workflow does not programmatically enforce final W membership, no
departure was observed in the completed G2 records.

For example, EP4700707A1 describes a digital-radiography-based
three-dimensional imaging method using acquired projection images and
calibrated capture geometry. Its reference query, G06T 12/10, was absent
from G0 but was uniquely reached by C at the main-group level, entered W
and the core set, and was retained in G2. This illustrates the
revision-adaptive navigation mechanism without establishing the semantic
correctness of every additional final symbol.

The trace audit localises the 145 G2 misses among completed positives:
19 query symbols were absent from W; 121 were present in W but absent
from L's consolidated core set; five entered the core set but were
absent from the final prediction. All 113 final query hits had been
present in the core set. Thus 121/145 misses (83.45\%) occurred between
candidate expansion and consolidated core selection. Among the 239
positives whose query symbol was available in W, 118 (49.37\%) had the
query symbol in the consolidated core set and 113 (47.28\%) retained it
in the final prediction. These descriptive transition counts locate the
largest observed loss but do not identify which model or instruction
caused it. The audit makes core selection a higher-priority intervention
for subsequent evaluation than an additional verification round alone.

\section{Discussion}\label{discussion}

The revision-defined evaluation establishes a distinction between making
a newly introduced IPC symbol available to a classifier and selecting it
from the available positions. The principal subdivision comparison
improved by 39.56 percentage points. The level-4 intermediate space
makes eligible new subgroups available beneath familiar main groups,
while navigation of the current hierarchy offers an additional route to
new or otherwise missed branches. The cross-group results illustrate the
latter function; they do not establish that every upper-level branch
itself was newly introduced. All completed G2 assignments were eligible
target-scheme entries, whereas the memory-only workflow frequently
emitted positions absent from the eligible scheme. These observations
concern the evaluated workflows, not the isolated effect of scheme
access or performance relative to fixed-label supervised classification.

The strongest diagnostic finding is that candidate availability
substantially exceeds exact assignment: 239/258 positive query symbols
were present in W, but only 113 of these 239 cases yielded a final query
hit. The intermediate core set contained 118 query symbols; 121
available query symbols had already been lost by that point, whereas
only five were lost afterwards. H02J 7/00 illustrates the distinction,
with 98.82\% main-group coverage but 32.94\% final query hits. Improving
discrimination among semantically close groups and subgroups, including
inherited scope and independently classifiable technical contributions,
is therefore a more targeted improvement direction than enlarging the
candidate pool indiscriminately. This error localisation is itself a
revision-specific evaluation result, not evidence that a particular
core-selection change will succeed.

Control reference disagreement is a central constraint on
interpretation. G2 produced 46 new-target assignments across 32
source-scope controls with disagreement, compared with three controls
with disagreement under G0. The mean output cardinality increased from
5.03 to 8.33 per case. More extensive exploration of structures,
functions, processes and technically limiting uses may recover
legitimate additional technical contributions, but may also generate
unsupported assignments. Neither scheme membership nor model-reported
supporting technical features establishes semantic correctness. Only one
of the 46 control new-target assignments originated from a C-only main
group; this is descriptive provenance, not evidence that navigation is
causally unrelated to over-assignment.

Independent IPC expert review of the 46 G2 control new-target
assignments could distinguish supported invention information, supported
additional information, unsupported assignments and indeterminate cases.
A separate final LLM core/non-core review could retain supported
principal and additional information while flagging unsupported or
uncertain assignments. Neither review was performed in the reported
experiment; their effect on positive recovery and control reference
disagreement requires separate evaluation.

The mean candidate-space reduction of 99.15\% shows how the level-4
intermediate space limits the volume of the current scheme supplied for
fine-grained assessment, not an overall reduction in computation: G2
needed about 9.13 times as many model calls and 6.40 times as many total
tokens as G0. A useful first comparator would keep the shared summary
and each case's frozen candidate set W unchanged, use the same patent
evidence and inherited-scope representation, and replace the multiround
assessment with single-pass assignment. Holding candidate access
constant would help distinguish the contribution of multistage
assessment from discovery and expansion; call and token costs, output
cardinality, query recovery and control disagreement should all be
reported. A subsequent hierarchy-aware retrieval comparator could
retrieve ancestor-enriched IPC definitions or main-group branches from
the same scheme version under a comparable candidate or inference
budget. Neither comparison was performed here, and the findings do not
establish RAG infeasibility or superiority to retrieval-based methods.

For patent offices, the immediate application is assisted review of
patents affected by scheme revisions: RCLs can identify revision scopes,
and eligible current-scheme descendants can provide a bounded set of
positions for examiner consideration. A deployable system would need
auditable evidence, versioned scheme inputs, explicit applicability
rules, and a way to abstain or flag uncertain recommendations for human
review. It would also benefit from deterministic final scheme and
candidate-membership checks. The high observed control disagreement and
inference cost preclude treating the evaluated workflow as a validated
replacement for examiner classification. No productivity gain or
operational deployment performance was measured.

\subsection{Limitations and
generalisability}\label{limitations-and-generalisability}

The revision-enriched cohort is restricted to five subdivision main
groups and one cross-group destination main group; it is not
representative of all IPC technologies or a general patent-office
workload. Office metadata can omit appropriate classifications, so
reference disagreement and scheme validity do not establish semantic
precision. Independent expert adjudication of additional assignments and
evidence attribution was not conducted. The Stage II scheme
representation contains main-group and subgroup titles and dot
hierarchy, without separate higher-level titles or all official notes,
references, priorities and complete definitions. Model pretraining
exposure cannot be excluded, and the recorded model configuration is
version-specific. The study compares complete workflows with different
prompts, caps, aggregation rules and compute budgets; it does not
estimate population-wide accuracy or full-label precision/F1. No BERT or
RAG baseline, matched-candidate single-pass comparison or component
ablation was performed; prior outcome inspection limits confirmatory
inference. The descriptive stage audit identifies where query symbols
were lost, not causal effects of specific changes to the workflow.

\subsection{Potential extension to
CPC}\label{potential-extension-to-cpc}

Revision-adaptive assignment is potentially relevant to the Cooperative
Patent Classification (CPC), which is maintained by the EPO and USPTO
and is subject to frequent revisions (EPO, 2023a, n.d.). A future
adaptation would navigate a version-specific CPC hierarchy, enumerate
appropriate descendants and apply hierarchy-aware verification using a
CPC-specific parser and assignability rules. The larger CPC label space
(more than 250,000 symbols reported by the EPO in 2023; EPO, 2023b)
makes bounded candidate generation a relevant design consideration, but
CPC-specific references, notes, indexing conventions, combination sets
and branch sizes require dedicated treatment. A separate
revision-defined CPC cohort is necessary. No CPC classification or
cross-scheme transfer experiment is reported here.

\section{Conclusion}\label{conclusion}

This study evaluates revision-adaptive assignment of newly introduced
IPC symbols without task-specific retraining, rather than automatic
revision-code conversion. Independent memory-based proposals and
explicit current-scheme navigation locate candidate main groups;
deterministic subtree expansion exposes their eligible current
descendants to cumulative-scope assessment and verification. In 320
paired formal cases, subdivision query-symbol recovery increased from
1.78\% to 41.33\%, cross-group recovery from 0\% to 60.61\%, and
exact-symbol candidate coverage reached 92.64\% while the candidate
space was reduced by a mean of 99.15\%. Hierarchical navigation uniquely
covered 29 positives, 21 of which yielded final hits. The largest
observed failure stage was between expansion and consolidated core
selection (121 of 145 misses). All final G2 assignments were eligible
current-scheme entries and members of their original candidate sets.
These findings support version-aware candidate generation for
examiner-assisted classification, while the increase in control
reference disagreement (4.84\% to 51.61\%) and inference cost limits the
interpretation of overall assignment quality. Independent expert
adjudication, matched-candidate comparisons and improved selective
assignment are necessary next steps before a claim of reliable
autonomous classification can be made.

\section*{Data availability}\label{data-availability}

This study used publicly available patent publications and official IPC
scheme data; no human participants were recruited for the reported
experiment. Patent publications can be accessed through Espacenet
(\url{https://worldwide.espacenet.com/}), and the IPC 2026.01 scheme and
revision concordance list are available from WIPO (2026b). Requests for
the study-specific sample manifest, prompts, configuration, case-level
outputs and analysis records may be directed to the authors, subject to
applicable institutional approval and data-use conditions. No public
repository for these study-specific materials is identified here; access
is conditional. The public sources alone do not reconstruct the selected
cohort, model configuration or statistical analysis.

\section*{Funding}\label{funding}

This research was conducted as part of the work item ``AI-Enabled
Enhancement of Bureau Administrative Programs'' of the Intellectual
Property Office, Ministry of Economic Affairs, Taiwan (R.O.C.).

\section*{Declaration of competing
interest}\label{declaration-of-competing-interest}

The authors declare that they have no known competing financial
interests or personal relationships that could have appeared to
influence the work reported in this paper.

\section*{Declaration of generative AI and AI-assisted technologies in
the writing
process}\label{declaration-of-generative-ai-and-ai-assisted-technologies-in-the-writing-process}

During the preparation of this work the authors used Claude (Anthropic)
and Gemini (Google) to assist with language editing, consistency
checking and drafting of manuscript revisions. After using these tools,
the authors reviewed and edited the content as needed and take full
responsibility for the content of the published article.

\section*{References}\label{references}
\begingroup\small\setlength{\parindent}{-1.5em}\setlength{\leftskip}{1.5em}\setlength{\parskip}{4pt}

Bekamiri, H., Hain, D. S., \& Jurowetzki, R. (2024). PatentSBERTa: A
deep NLP based hybrid model for patent distance and classification using
augmented SBERT. Technological Forecasting and Social Change, 206,
123536. \url{https://doi.org/10.1016/j.techfore.2024.123536}

Chen, J., Xiao, S., Zhang, P., Luo, K., Lian, D., \& Liu, Z. (2024).
M3-Embedding: Multi-linguality, multi-functionality, multi-granularity
text embeddings through self-knowledge distillation. In Findings of the
Association for Computational Linguistics: ACL 2024 (pp. 2318--2335).
Association for Computational Linguistics.
\url{https://doi.org/10.18653/v1/2024.findings-acl.137}

Devlin, J., Chang, M.-W., Lee, K., \& Toutanova, K. (2019). BERT:
Pre-training of deep bidirectional transformers for language
understanding. In Proceedings of the 2019 Conference of the North
American Chapter of the Association for Computational Linguistics: Human
Language Technologies, Volume 1 (pp. 4171--4186). Association for
Computational Linguistics. \url{https://doi.org/10.18653/v1/N19-1423}

Elmi, Z. (2026). H-ProtoRAG: A hierarchical prototype-based
retrieval-augmented framework for multilingual CPC patent classification
and prior-art retrieval. Information Processing \& Management, 63(7),
104861. \url{https://doi.org/10.1016/j.ipm.2026.104861}

Emer, L., Lippi, M., Mina, A., \& Vandin, A. (2026). Large language
models, encoder architectures and hybrid approaches for patent
classification {[}Preprint{]}. arXiv:2601.23200v2.
\url{https://arxiv.org/abs/2601.23200v2}

European Patent Office (EPO). (n.d.). Cooperative Patent Classification
(CPC).
\url{https://www.epo.org/en/searching-for-patents/helpful-resources/first-time-here/classification/cpc}

European Patent Office (EPO). (2023a, October 9). Monitoring revisions
of the IPC/CPC classification scheme.
\url{https://www.epo.org/en/searching-for-patents/helpful-resources/patent-knowledge-news/monitoring-revisions-ipccpc}

European Patent Office (EPO). (2023b, November 7). New CPC text
categoriser is powered by AI.
\url{https://www.epo.org/en/news-events/news/new-cpc-text-categoriser-powered-ai}

Jiang, L., Sun, W., \& Goetz, S. (2026). Reasoning for hierarchical text
classification: The case of patents. In Findings of the Association for
Computational Linguistics: ACL 2026 (pp. 11127--11142). Association for
Computational Linguistics.
\url{https://doi.org/10.18653/v1/2026.findings-acl.541}

Kamateri, E., Salampasis, M., \& Diamantaras, K. (2023). An ensemble
framework for patent classification. World Patent Information, 75,
102233. \url{https://doi.org/10.1016/j.wpi.2023.102233}

Kamateri, E., Salampasis, M., \& Perez-Molina, E. (2024). Will AI solve
the patent classification problem? World Patent Information, 78, 102294.
\url{https://doi.org/10.1016/j.wpi.2024.102294}

Lewis, P., Perez, E., Piktus, A., Petroni, F., Karpukhin, V., Goyal, N.,
Küttler, H., Lewis, M., Yih, W.-t., Rocktäschel, T., Riedel, S., \&
Kiela, D. (2020). Retrieval-augmented generation for knowledge-intensive
NLP tasks. Advances in Neural Information Processing Systems, 33,
9459--9474.
\url{https://proceedings.neurips.cc/paper/2020/hash/6b493230205f780e1bc26945df7481e5-Abstract.html}

Mylonas, N., Karlos, S., \& Tsoumakas, G. (2023). WeakMeSH: Leveraging
provenance information for weakly supervised classification of
biomedical articles with emerging MeSH descriptors. Artificial
Intelligence in Medicine, 137, 102505.
\url{https://doi.org/10.1016/j.artmed.2023.102505}

Tabatabaei, S. A., Fancher, S., Parsons, M., \& Askari, A. (2025). Can
large language models serve as effective classifiers for hierarchical
multi-label classification of scientific documents at industrial scale?
In Proceedings of the 31st International Conference on Computational
Linguistics: Industry Track (pp. 163--174). Association for
Computational Linguistics.
\url{https://aclanthology.org/2025.coling-industry.14/}

World Intellectual Property Organization (WIPO). (n.d.). Frequently
asked questions: International Patent Classification (IPC).
\url{https://www.wipo.int/en/web/classification-ipc/faq}

World Intellectual Property Organization (WIPO). (2026a). Guide to the
International Patent Classification (2026).
\url{https://www.wipo.int/edocs/pubdocs/en/wipo-guide-ipc-2026-en-guide-to-the-international-patent-classification-2026.pdf}

World Intellectual Property Organization (WIPO). (2026b). International
Patent Classification (IPC 2026.01): Scheme and revision concordance
list (master files).
\url{https://www.wipo.int/classifications/data/ipc/ITSupport_and_download_area/20260101/MasterFiles/}

Yoshikawa, N., \& Krestel, R. (2025). Do large language models
understand patents? Enhancing patent classification through AI-generated
summaries. World Patent Information, 81, 102353.
\url{https://doi.org/10.1016/j.wpi.2025.102353}

Zheng, W., Li, X., Cui, G., \& Chen, S. (2026). Contrastive learning
enhanced retrieval-augmented few-shot framework for multi-label patent
classification. PLOS ONE, 21(1), e0341118.
\url{https://doi.org/10.1371/journal.pone.0341118}

\endgroup

\end{document}